\documentclass[11pt]{article}

\usepackage[preprint]{acl}
\usepackage{times}
\usepackage{latexsym}
\usepackage[T1]{fontenc}
\usepackage[utf8]{inputenc}
\usepackage{microtype}
\usepackage{inconsolata}
\usepackage{amsmath}
\usepackage{amssymb}
\usepackage{amsthm}
\usepackage{booktabs}
\usepackage{graphicx}
\usepackage{xcolor}
\usepackage{enumitem}
\usepackage{xspace}
\usepackage{tikz}
\usetikzlibrary{arrows.meta,calc,positioning}
\usepackage{algorithm}
\usepackage{algpseudocode}

\newtheorem{proposition}{Proposition}
\newcommand{\method}{\textup{\textsc{Reservoir}}\xspace}
\newcommand{\ttft}{TTFT\xspace}
\newcommand{\tpot}{TPOT\xspace}

\title{Tokens in the Bank: Cumulative Deadlines and Slack Reserves for
Chunked-Prefill LLM Serving}

\author{
Chao Wang$^{1}$,
Ye Liu$^{1}$,
Siyu Li$^{2}$,
Qing Yang$^{3}$,
Jin Wei$^{3}$,
Gai Liu$^{1}$\\
$^{1}$School of Computer Science and Engineering, Central South University\\
$^{2}$School of Information Science and Engineering, Chongqing Jiaotong University\\
$^{3}$School of Computing and Artificial Intelligence, Southwest Jiaotong University
}

\begin{document}
\maketitle

\begin{abstract}
Chunked prefill lets a serving system mix prompt processing into decoding
iterations, and deadline-aware schedulers size each chunk so that the
iteration finishes before the earliest next-token deadline.  Measuring that
deadline from the last emitted token discards the slack a request
accumulates when earlier iterations run fast, and filling the budget exactly
leaves no room for mispredictions.  We present \method, which uses
\emph{cumulative} token deadlines, so that the $m$-th token after the first is
due at $mD$, with a jitter cap on single gaps.  Slack banked by fast
iterations funds larger chunks and a reserve, sized by an online quantile of
prediction residuals, that absorbs mispredictions.  For time to first token
(TTFT), \method orders waiting prefills by laxity, packs several per
iteration, and stops spending work on requests that provably cannot meet
their deadline.  Serving Qwen2.5-7B with vLLM at 85\% load, \method raises
goodput by 19.9\% over per-token deadlines and TTFT attainment from 69.6\% to
82.7\%, with the largest gains at 85--100\% load.  Its reserve adds up to 9.8
points of mean-SLO attainment under host stalls, although rare long stalls still
exceed its target miss rate.
\end{abstract}

\section{Introduction}

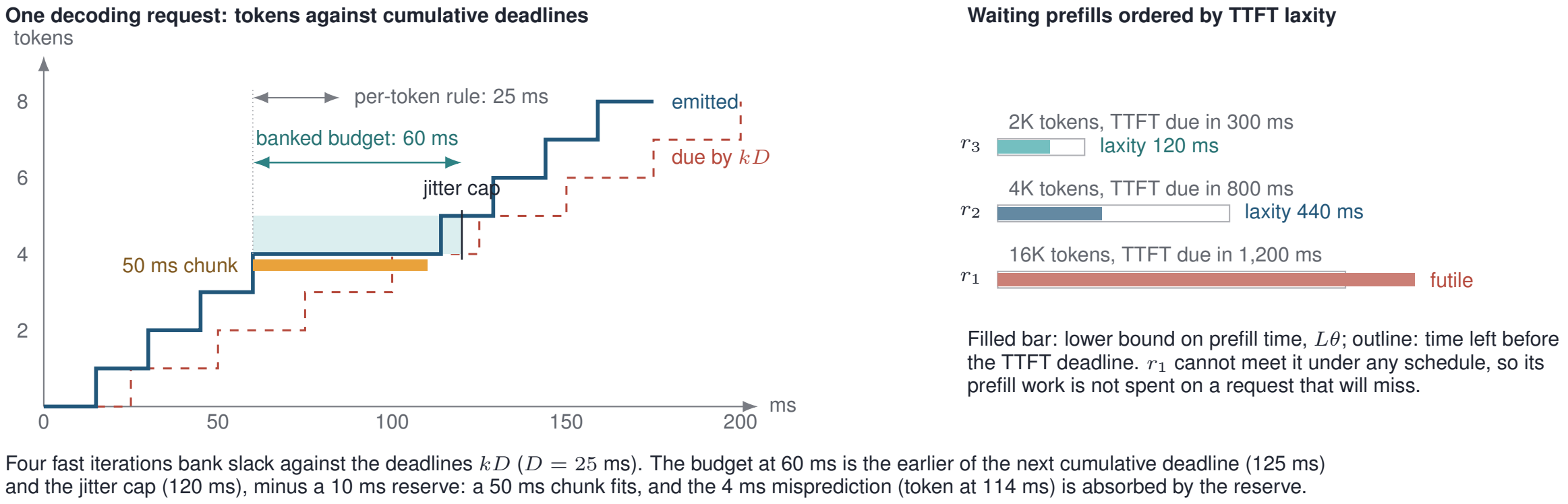
\begin{figure*}[t]
\centering
\resizebox{\textwidth}{!}{
\definecolor{rBlue}{HTML}{22577A}
\definecolor{rAqua}{HTML}{38A3A5}
\definecolor{rGold}{HTML}{E9A23B}
\definecolor{rRed}{HTML}{B5483B}
\definecolor{rInk}{HTML}{1F2430}
\def\ftiny{\fontsize{7}{8}\selectfont}
\begin{tikzpicture}[
  font=\sffamily\scriptsize,
  >=Latex,
  head/.style={anchor=west, text=rInk, font=\sffamily\scriptsize\bfseries},
  note/.style={text=rInk!70, font=\sffamily\ftiny, align=center},
]
\def\sx{0.042}  
\def\sy{0.46}   
\node[head] at (-0.6,4.7) {One decoding request: tokens against cumulative deadlines};
\draw[->, rInk!60, line width=0.5pt] (0,0) -- ({205*\sx},0) node[right, note] {ms};
\draw[->, rInk!60, line width=0.5pt] (0,0) -- (0,{9.2*\sy}) node[above, note] {tokens};
\foreach \t in {0,50,100,150,200}
  \node[note] at ({\t*\sx},-0.18) {\t};
\foreach \k in {2,4,6,8}
  \node[note, anchor=east] at (-0.05,{\k*\sy}) {\k};
\draw[rRed, dashed, line width=0.7pt]
  (0,0) \foreach \k in {1,...,8} { -- ({25*\k*\sx},{(\k-1)*\sy}) -- ({25*\k*\sx},{\k*\sy}) };
\node[note, text=rRed, anchor=west] at ({177*\sx},{6.5*\sy}) {due by $kD$};
\fill[rAqua!18] ({60*\sx},{4*\sy}) rectangle ({120*\sx},{5*\sy});
\draw[rBlue, line width=1.3pt] (0,0)
  -- ({15*\sx},0) -- ({15*\sx},{1*\sy}) -- ({30*\sx},{1*\sy}) -- ({30*\sx},{2*\sy})
  -- ({45*\sx},{2*\sy}) -- ({45*\sx},{3*\sy}) -- ({60*\sx},{3*\sy}) -- ({60*\sx},{4*\sy})
  -- ({114*\sx},{4*\sy}) -- ({114*\sx},{5*\sy}) -- ({129*\sx},{5*\sy}) -- ({129*\sx},{6*\sy})
  -- ({144*\sx},{6*\sy}) -- ({144*\sx},{7*\sy}) -- ({159*\sx},{7*\sy}) -- ({159*\sx},{8*\sy})
  -- ({175*\sx},{8*\sy});
\node[note, text=rBlue, anchor=west] at ({177*\sx},{8*\sy}) {emitted};
\draw[rInk!40, line width=0.4pt, densely dotted] ({60*\sx},{4*\sy}) -- ({60*\sx},{8.3*\sy});
\draw[<->, rAqua!80!black, line width=0.6pt] ({60*\sx},{6.4*\sy}) -- ({120*\sx},{6.4*\sy});
\node[note, text=rAqua!70!black, anchor=south] at ({90*\sx},{6.45*\sy}) {banked budget: 60 ms};
\draw[<->, rInk!60, line width=0.5pt] ({60*\sx},{8.1*\sy}) -- ({85*\sx},{8.1*\sy});
\node[note, anchor=west] at ({86*\sx},{8.1*\sy}) {per-token rule: 25 ms};
\fill[rGold] ({60*\sx},{3.55*\sy}) rectangle ({110*\sx},{3.85*\sy});
\node[note, text=rGold!55!black, anchor=east] at ({59*\sx},{3.7*\sy})
  {50 ms chunk};
\draw[rInk, line width=0.6pt] ({120*\sx},{3.85*\sy}) -- ({120*\sx},{5.15*\sy});
\node[note, text=rInk, anchor=south] at ({120*\sx},{5.15*\sy}) {jitter cap};
\node[note, anchor=north west, align=left, text=rInk] at (-0.6,-0.45)
  {Four fast iterations bank slack against the deadlines $kD$ ($D=25$ ms).
   The budget at 60 ms is the earlier of the next cumulative deadline (125 ms)\\
   and the jitter cap (120 ms), minus a 10 ms reserve: a 50 ms chunk fits, and
   the 4 ms misprediction (token at 114 ms) is absorbed by the reserve.};

\def\qx{11.0}
\node[head] at (\qx,4.7) {Waiting prefills ordered by TTFT laxity};
\foreach \y/\name/\len/\due/\lb/\lax/\col/\tag in {
  3.15/$r_3$/2K/300/180/120/rAqua/{served first},
  2.35/$r_2$/4K/800/360/440/rBlue/{next},
  1.55/$r_1$/16K/1{,}200/1{,}440/-240/rRed/{futile: redirect}} {
  \node[note, text=rInk, anchor=east] at (\qx+0.45,\y) {\name};
  \node[note, anchor=west] at (\qx+0.5,\y+0.27) {\len\ tokens, TTFT due in \due\ ms};
}
\def\bs{0.0035}
\foreach \y/\due/\lb/\col in {3.15/300/180/rAqua, 2.35/800/360/rBlue, 1.55/1200/1440/rRed} {
  \draw[rInk!35, line width=0.5pt] (\qx+0.5,\y-0.12) rectangle ({\qx+0.5+\due*\bs},\y+0.08);
  \fill[\col!70] (\qx+0.5,\y-0.1) rectangle ({\qx+0.5+\lb*\bs},\y+0.06);
}
\node[note, text=rRed, anchor=west] at ({\qx+0.5+1440*\bs+0.05},1.53) {futile};
\node[note, text=rAqua!70!black, anchor=west] at ({\qx+0.5+300*\bs+0.05},3.13) {laxity 120 ms};
\node[note, text=rBlue, anchor=west] at ({\qx+0.5+800*\bs+0.05},2.33) {laxity 440 ms};
\node[note, anchor=north west, align=left, text=rInk] at (\qx,1.05)
  {Filled bar: lower bound on prefill time, $L\theta$;
   outline: time left before\\the TTFT deadline.  $r_1$ cannot meet it under any
   schedule, so its\\prefill work is not spent on a request that will miss.};
\end{tikzpicture}}
\caption{Overview of \method on a toy example (Appendix~\ref{app:example}).
\textbf{Left:} a decoding request emits its first four tokens every 15~ms,
ahead of the cumulative deadlines $kD$ with $D=25$~ms.  At 60~ms, the next
cumulative deadline is 125~ms and the jitter cap is 120~ms, so the banked
budget is 60~ms instead of the 25~ms a per-token deadline allows; keeping a
10~ms reserve, \method admits a prefill chunk predicted to take 50~ms, and
the 4~ms misprediction is absorbed.  \textbf{Right:} waiting prefills are
ordered by laxity, the time left before their \ttft deadline minus a lower
bound on their remaining prefill time.  $r_3$ is served first, and $r_1$ cannot
meet its deadline under any schedule, so it is redirected instead of
consuming prefill budget.}
\label{fig:overview}
\end{figure*}

Interactive LLM services stream tokens to users and are judged by two
latency objectives: time to first token (\ttft), which depends on how quickly
a prompt is prefilled, and time per output token (\tpot), which depends on how
regularly decoding iterations complete.  Continuous batching schedules work
at the granularity of iterations \citep{yu2022orca,kwon2023vllm}, and chunked
prefill splits long prompts so that their processing can be mixed into
decoding iterations without stalling them \citep{agrawal2024sarathi}.  How much
prefill to admit into each iteration is then the central scheduling
decision: too little delays first tokens, too much delays every decoding
request in the batch.

Deadline-aware schedulers answer this by sizing each chunk so that the
predicted iteration time fits before the earliest next-token deadline of the
active requests, a design that VelServe identifies in SLO-aware schedulers
\citep{chen2025slosserve,datta2026velserve}.  Two aspects of this rule leave
performance and robustness on the table.  First, the deadline is usually
measured from each request's last emitted token, so a request that has run
ahead of its target for many iterations has no more budget than one that is
barely on time; the slack it accumulated is discarded.  Second, filling the
budget exactly leaves no margin: when an iteration runs longer than
predicted, because of a host stall or a misprediction, every request in the
batch misses together, and long responses accumulate many such misses
\citep{datta2026velserve}.  Prefill selection, finally, is usually first-come
first-served, which spends prefill work on long prompts that will miss their
\ttft deadline anyway while shorter prompts behind them also miss.

We present \method (Figure~\ref{fig:overview}), which treats decoding slack as
a reservoir that fills when iterations run fast and is drawn down when a
large chunk is worth admitting.  Each active request carries a
\emph{cumulative} deadline schedule: its $m$-th token after the first is due at
$mD$, which is exactly the condition that its average token interval stays
within $D$ at every point of the response, and a jitter cap $J$ bounds any
single gap.  The iteration budget is the earliest of these deadlines minus a
\emph{reserve}, an online estimate of the upper quantile of prediction
residuals, so that mispredictions are absorbed by banked slack rather than
by deadline misses.  For waiting prompts, \method orders requests by laxity,
packs several into one iteration when the budget allows, and applies a
futility test that identifies requests that cannot meet their \ttft deadline
under any schedule, so that their work can be redirected.

Serving Qwen2.5-7B with vLLM on long-prompt workloads at 85\% load, \method
raises goodput by 19.9\% over the same scheduler with per-token deadlines
and by 28\% over a fixed chunk, mostly by meeting more first-token
deadlines (82.7\% against 69.6\%) while keeping more than 93\% of responses
within their \tpot and jitter objectives.  The gain is largest between 85\%
and 100\% load and shrinks under sustained overload, the reserve recovers
3.5 to 9.8 points of attainment under mispredictions and host stalls, and the
futility test never prunes a request that could have met its deadline.

Our contributions are:
\begin{itemize}[leftmargin=*,nosep]
  \item \textbf{Cumulative token deadlines:} a deadline schedule with a
  jitter cap that banks the slack of fast iterations and provably never
  yields a smaller budget than per-token deadlines for requests on schedule.
  \item \textbf{Slack reserves:} a residual-quantile reserve kept out of every
  budget, which makes deadlines robust to mispredictions up to its size and
  is funded by banked slack rather than by smaller chunks.
  \item \textbf{Laxity-ordered packing with futility pruning:} \ttft-aware
  selection and packing of several prefills per iteration, with a futility
  test that is sound for any schedule.
\end{itemize}

\section{Preliminaries}
\label{sec:prelim}

\paragraph{Iteration model.}
At iteration $t$, starting at time $s_t$, the scheduler runs one decoding
step for every request in the active set $A_t$ and admits $c$ prefill tokens
from one or more waiting requests.  The iteration takes $T(n,c)$ time for
$n=|A_t|$, where $T$ is nondecreasing in both arguments; a runtime provides a
profiled or fitted predictor $\widehat T$.  Kernel and cache improvements
change the shape of $T$ \citep{dao2022flashattention,ye2025flashinfer,
xionglong} but not the need to decide $c$.

\paragraph{Per-token deadlines.}
A deadline-aware chunked-prefill scheduler gives active request $i$, whose
last token completed at $\ell_i$, the deadline $\ell_i+D$, and admits the
largest $c$ with $\widehat T(n,c)\leq\min_i(\ell_i+D)-s_t$.  With an exact
predictor, this choice is safe for the next token of every active request and
maximizes immediate prefill progress, and it can be found by binary search
because $T$ is monotone in $c$.

\paragraph{Objectives.}
Request $r$ arriving at $a_r$ has a \ttft deadline $a_r+F$.  Let its first
token complete at $t_0$ and its $m$-th subsequent token at $t_m$.  Its mean
time per output token over the first $m$ intervals is $(t_m-t_0)/m$, and the
request meets the \emph{prefix-mean} \tpot objective if
\begin{equation}
  \frac{t_m-t_0}{m}\leq D\qquad\text{for every }m\geq1,
  \label{eq:prefix}
\end{equation}
which is stronger than bounding only the mean over the whole response, since
it also forbids a slow start followed by a fast finish.  A jitter cap $J$
additionally bounds every single interval, $t_m-t_{m-1}\leq J$.  A request
attains its mean SLO when it meets the \ttft deadline and
Equation~\ref{eq:prefix}, and goodput is the rate of such requests.

\paragraph{Where per-token deadlines lose slack.}
Suppose $D=50$~ms and a decoding batch runs at 30~ms per iteration.  After
ten tokens, a request is 200~ms ahead of the prefix-mean objective, yet a
per-token deadline still allows the next iteration only 50~ms, the same as
for a request that is exactly on time.  The 200~ms could have funded one
much larger prefill chunk, or absorbed a stall, without any request missing
Equation~\ref{eq:prefix}.  Per-token deadlines thus enforce a stricter
objective than the one users are promised, and pay for it with smaller
chunks.

\section{\method}
\label{sec:method}

\subsection{Cumulative Token Deadlines}
\label{sec:cum}

Let request $i$ emit its first token at $f_i$ and, by time $s_t$, $m_i$ further
tokens, the last at $\ell_i$.  Its next token is due at
\begin{equation}
  d_i=\min\bigl(f_i+(m_i+1)D,\ \ell_i+J\bigr),
  \label{eq:deadline}
\end{equation}
where $J\geq D$ is a jitter cap.  The first term is the cumulative schedule:
meeting it for every token means that, after any number of tokens, the
average interval since the first token is at most $D$, which is the usual
definition of mean \tpot applied to every prefix of the response.  The second
term bounds any single gap, which keeps a stream from stalling visibly even
when it is far ahead.  When a request falls behind its schedule,
$f_i+(m_i+1)D<\ell_i+D$, and the deadline tightens until the request catches up.

\paragraph{Joining, leaving, and heterogeneous objectives.}
A request joins the active set when its prefill completes and its first
token is emitted, which fixes $f_i$; its schedule then starts with zero banked
slack, so a newly admitted request never borrows against tokens it has not
produced.  A finishing request leaves the minimum in
Equation~\ref{eq:deadline}, which can only enlarge the budget.  If the
runtime preempts a request and swaps its cache out, its schedule keeps
running, so on resumption the request is behind and its tight deadline
gives it priority in the budget.  Requests may carry their own $D_i$ and
$J_i$, for example an interactive class and a batch class; the budget is the
earliest deadline across classes, so a strict class automatically limits
chunks only when its own slack is low.

\subsection{Slack Reserves}
\label{sec:reserve}

The iteration budget is
\begin{equation}
  B_t=\min_{i\in A_t}d_i-s_t-R_t,
  \label{eq:budget}
\end{equation}
where $R_t$ is a reserve kept out of every budget, and \method admits the
largest prefill admission whose predicted time fits, found by binary search
as before.  The reserve tracks the $(1-\varepsilon)$-quantile of the residual
$e=T_{\mathrm{actual}}-\widehat T$ of recent iterations with a stochastic
approximation update \citep{robbins1951stochastic},
\begin{equation}
  R_{t+1}=R_t+\eta\bigl(\mathbf{1}[e_t>R_t]-\varepsilon\bigr),
  \label{eq:quantile}
\end{equation}
which raises the reserve after an underestimate and lowers it slowly
otherwise.  Under per-token deadlines, a reserve directly shrinks every
chunk; under cumulative deadlines, it is paid from banked slack whenever the
batch is ahead of schedule, so robustness costs chunk size only when slack
runs out.

\paragraph{Reserve details.}
The reserve starts at a high quantile of residuals measured while profiling
the cost model, so the first iterations are conservative.  Residuals grow
with the batch size and the admitted tokens, so \method keeps one tracker per
bucket of batch size and uses the tracker of the current bucket.  The
constant step $\eta$ lets the reserve follow slow changes in the residual
distribution, such as a warming cache or a change in prompt mix, at the cost
of fluctuations of order $\eta$ around the quantile; a cap $R_{\max}$ prevents a
burst of stalls from disabling prefill entirely.  Unlike a multiplicative
margin on $\widehat T$, the reserve is an additive time that does not grow with
the chunk, which matches host stalls and launch jitter that occur regardless
of how much prefill an iteration carries.

\subsection{Laxity-Ordered Packing and Futility}
\label{sec:pack}

Let $\theta=\min_{1\leq c\leq C_{\max}}T(0,c)/c$ be the smallest prefill time per
token the device achieves.  A waiting request $r$ with $L_r$ prompt tokens left
cannot finish its prefill before $s_t+L_r\theta$, so its \emph{laxity}
\begin{equation}
  \lambda_r=a_r+F-s_t-L_r\theta
  \label{eq:laxity}
\end{equation}
is the time it can afford to wait.  \method fills the budget in increasing
order of laxity, least-laxity first, giving each request either its whole
remaining prompt or the largest chunk that still fits, so that a short prompt
that would finish in this iteration is not held behind a long one.  A
request with $\lambda_r<0$ cannot meet its \ttft deadline under any schedule
(Proposition~\ref{prop:futile}); \method stops spending prefill on it and
hands it to the system's overload policy, such as redirection to another
replica or completion as a best-effort request.  Algorithm~\ref{alg:reservoir}
summarizes one iteration.

\paragraph{Cost of packed prefills.}
A prefill chunk that starts at offset $o$ of its prompt attends to the $o$
tokens before it, so its cost grows with $o$ as well as with its length.
\method therefore queries the predictor with the offsets of all admitted
chunks, $\widehat T(n,(c_1,o_1),\dots,(c_k,o_k))$, which is still nondecreasing in
the length of the last chunk, so the binary search for each packed request
remains valid.  The futility constant $\theta$ is measured at offset zero; since
the cost per token only grows with the offset, it remains a lower bound for
every chunk.

\subsection{Overload Behavior}
\label{sec:overload}

When the earliest deadline is already close, the budget of
Equation~\ref{eq:budget} is non-positive and \method runs a decoding-only
iteration.  This happens in two situations.  A request that has fallen behind
its schedule has a tight cumulative deadline until it catches up, and
decoding-only iterations shorter than $D$ reduce its lateness at every step
(Proposition~\ref{prop:catchup}).  Under sustained overload, many requests
are behind at once and budgets stay small; \method then degrades to the
behavior of a per-token scheduler with a reserve, and the futility test
directs prefill work to the requests that can still be served.  As long as a
decoding-only iteration takes clearly less than $D-R$, every late request
recovers within a bounded number of iterations, after which on-schedule
requests leave a positive budget at the start of each iteration and prefill
resumes; admission control remains responsible for keeping the arrival rate
within capacity.

\begin{algorithm}[t]
\caption{\method for one iteration at time $s$.}
\label{alg:reservoir}
\small
\begin{algorithmic}[1]
\State $B\gets\min_{i\in A}\min(f_i+(m_i+1)D,\ \ell_i+J)-s-R$
\State $P\gets$ waiting requests with $\lambda_r\geq0$, by increasing $\lambda_r$
\State Mark requests with $\lambda_r<0$ as futile
\State $c\gets0$
\For{$r\in P$}
  \State $x\gets$ largest $x\leq L_r$ with $\widehat T(|A|,c+x)\leq B$
  \State admit $x$ tokens of $r$;\ $c\gets c+x$
  \If{$x<L_r$} \textbf{break} \EndIf
\EndFor
\State Run the iteration; observe $e=T_{\mathrm{actual}}-\widehat T(|A|,c)$
\State $R\gets R+\eta(\mathbf{1}[e>R]-\varepsilon)$
\end{algorithmic}
\end{algorithm}

\section{Analysis}
\label{sec:analysis}

\begin{proposition}[Prefix means]
\label{prop:prefix}
A request meets every cumulative deadline $f_i+mD$ for $m\geq1$ if and only if it
meets the prefix-mean objective of Equation~\ref{eq:prefix}.
\end{proposition}
\noindent
Cumulative deadlines are therefore not a relaxation of the promised
objective but an exact implementation of it, and the jitter cap adds the
only per-token constraint.

\begin{proposition}[Banked budgets]
\label{prop:bank}
If active request $i$ has met all of its cumulative deadlines so far, then
$d_i\geq\ell_i+D$.  Consequently, if every active request is on schedule, the
budget of Equation~\ref{eq:budget} is at least the per-token budget
$\min_i(\ell_i+D)-s_t$ with the same reserve, and it exceeds that budget by at
least $\min_i(d_i-\ell_i-D)\geq0$.
\end{proposition}
\noindent
Banking therefore never shrinks a chunk for requests on schedule, and the
chunk grows by the slack of the tightest request.

\begin{proposition}[Bounded banking]
\label{prop:bounded}
For any active set, the cumulative budget exceeds the per-token budget with
the same reserve by at most $J-D$.
\end{proposition}
\noindent
The jitter cap thus bounds how far \method departs from per-token behavior
in a single iteration; with $J=D$, budgets are never larger than per-token
ones, and they are smaller only for requests that are behind schedule.

\begin{proposition}[Reserve]
\label{prop:reserve}
If the admitted work satisfies $\widehat T\leq B_t$ and the actual duration
satisfies $T_{\mathrm{actual}}\leq\widehat T+R_t$, then every active request
meets the deadline $d_i$ of Equation~\ref{eq:deadline}.  If residuals are
i.i.d.\ and $R_t$ is at least their $(1-\varepsilon)$-quantile, each iteration
misses some deadline with probability at most $\varepsilon$.
\end{proposition}
\noindent
The reserve thus converts prediction error into consumed slack.  When it is
funded by banked slack, the chunk is as large as it would be without a
reserve under per-token deadlines.

\begin{proposition}[Sound futility]
\label{prop:futile}
For any schedule that admits at most $C_{\max}$ prefill tokens per
iteration, request $r$ completes its prefill no earlier than $s_t+L_r\theta$.
Hence $\lambda_r<0$ implies that $r$ cannot meet its \ttft deadline.
\end{proposition}
\noindent
The test uses only a device constant and the remaining prompt length, so it
never prunes a request that some schedule could still serve on time.

\begin{proposition}[Catch-up]
\label{prop:catchup}
Let request $i$ be late by $\Delta>0$, that is, $\ell_i=f_i+m_iD+\Delta$, and let
every subsequent iteration take at most $\tau<D$.  Then the request is back on
its cumulative schedule after at most $\lceil\Delta/(D-\tau)\rceil$ iterations.
\end{proposition}
\noindent
With decoding-only iterations, $\tau$ is the cost of one decoding step for the
current batch, so a request recovers quickly whenever decoding alone is well
within the target.

\paragraph{Overhead.}
Computing the budget takes the minimum of the active deadlines, which a heap
maintains in $O(\log|A|)$ per update.  Each packed request costs a binary
search with $O(\log C_{\max})$ predictor queries, the laxity order is a heap
over a key that does not depend on time, and the reserve update is constant
time.  All of this runs on the host while the previous iteration executes.

Proofs are in Appendix~\ref{app:proofs}.

\section{Experiments}
\label{sec:experiments}

\subsection{Setup}
\label{sec:setup}

We serve Qwen2.5-7B-Instruct in BF16 with vLLM \citep{kwon2023vllm} and a
custom scheduler, one replica per A100-80GB GPU, and run four independent
replicas.  The workload mixes long prompts of 2K to 32K tokens with outputs
of 128 to 512 tokens.  The objectives are a \ttft deadline of $F=2.5$~s, a
mean time per output token of $D=50$~ms, and a jitter cap of $J=100$~ms.
\method uses $C_{\max}=2{,}048$, $\varepsilon=0.01$, and a reserve step of
$\eta=0.5$~ms.  Each configuration runs for 15 minutes with three arrival
seeds, discarding a two-minute warm-up, and the main load is 85\% of the
saturation throughput of one replica.  A request attains \ttft if its first
token meets the deadline, prefix-mean \tpot if every prefix of its response
has mean interval at most $D$, and jitter if no interval exceeds $J$.  \emph{Mean-SLO attainment}
requires both the \ttft and the prefix-mean \tpot objectives, jitter
attainment and the 99th-percentile token interval are reported separately,
and goodput is the rate of requests that attain the mean SLO.  Requests marked futile count as misses, so the futility test
cannot raise goodput by discarding work.  We compare with first-come
first-served vLLM scheduling and Sarathi-Serve's fixed chunk
\citep{agrawal2024sarathi}, and we isolate the two deadline mechanisms with
two variants of \method that keep laxity ordering, multi-request packing,
and futility pruning: \emph{per-token deadline} replaces cumulative deadlines
with per-token ones and removes the reserve, and \emph{per-token + reserve}
replaces only the deadlines.

\subsection{Main Results}
\label{sec:main}

\begin{table}[t]
\centering
\small
\setlength{\tabcolsep}{3pt}
\begin{tabular}{@{}lccccc@{}}
\toprule
Scheduler & \ttft & \tpot & Jitter & Mean & Goodput \\
\midrule
vLLM FCFS & 59.4 & 80.7 & 77.9 & 48.8 & 1.46 \\
Sarathi fixed chunk & 71.8 & 84.2 & 80.5 & 61.0 & 1.83 \\
Per-token deadline & 69.6 & 91.3 & 89.6 & 65.2 & 1.96 \\
Per-token + reserve & 66.8 & \textbf{95.2} & \textbf{94.6} & 64.1 & 1.92 \\
\method & \textbf{82.7} & 94.6 & 93.7 & \textbf{78.4} & \textbf{2.35} \\
\bottomrule
\end{tabular}
\caption{Results at 85\% load: attainment (\%) of the \ttft deadline,
prefix-mean \tpot, and the jitter cap, mean-SLO attainment (\ttft and
\tpot), and goodput in requests per second per replica.  Both per-token rows
share \method's prefill selection.}
\label{tab:main}
\end{table}

Table~\ref{tab:main} shows that \method raises mean-SLO attainment from
65.2\% with per-token deadlines to 78.4\%, and goodput from 1.96 to 2.35
requests per second, a 19.9\% gain; against Sarathi's fixed chunk the gain is
28\%.  Because both per-token variants use the same prefill selection as
\method, this difference isolates the deadlines: banked slack admits larger
chunks, so \method meets the \ttft deadline for 82.7\% of requests against
69.6\%, while keeping \tpot and jitter attainment above 93\%.  Adding the
reserve to per-token deadlines shows why the reserve must be funded by
banked slack: it raises \tpot and jitter attainment to 95.2\% and 94.6\%,
slightly above \method, but lowers \ttft attainment to 66.8\% because the
reserve can only shrink chunks, so mean-SLO attainment falls to 64.1\%.  The ablations make
the mechanism visible: with cumulative deadlines, the mean admitted chunk
is 768 tokens, against 405 with per-token deadlines and the same reserve
(Table~\ref{tab:ablation}), so each long prompt needs about half as many
iterations to reach its first token.  First-come first-served vLLM
scheduling, which admits prefill without regard to decoding deadlines,
attains only 48.8\%, and its \tpot and jitter attainment are the lowest of
all schedulers.

\begin{figure}[t]
\centering
\includegraphics[width=\columnwidth]{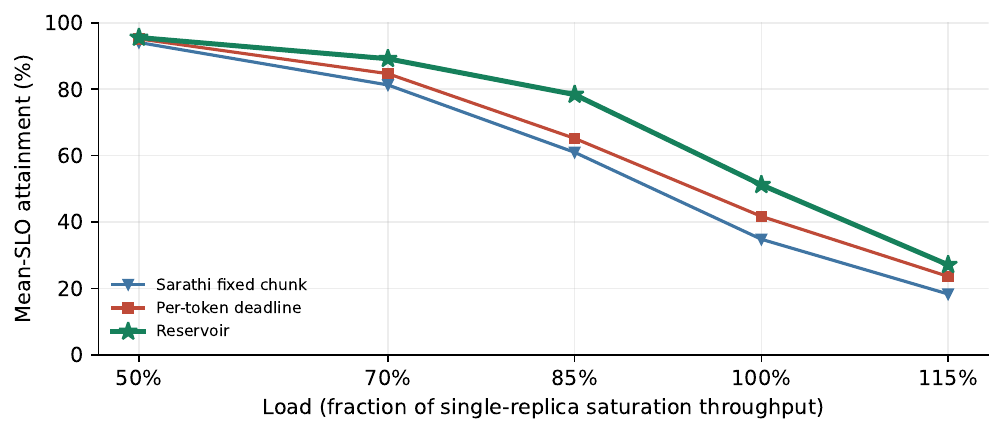}
\caption{Mean-SLO attainment as load grows from 50\% to 115\% of the
saturation throughput of one replica.}
\label{fig:load}
\end{figure}

Figure~\ref{fig:load} sweeps the load.  At 50\%, all schedulers attain
almost every request, and \method's lead over per-token deadlines is 0.4
points.  The lead grows to 4.5 points at 70\% and peaks at 13.2 points at
85\%, where decoding is often ahead of schedule and banked slack is
plentiful, and it is still 9.5 points at full load.  Under sustained
overload, at 115\%, slack runs out and the lead shrinks to 3.5 points.  The
shape matches the mechanism: at light load, budgets rarely bind and every
scheduler admits whole prompts; near saturation, decoding iterations are
long enough that per-token budgets admit little prefill, while banked slack
still funds large chunks; and in overload, requests fall behind their
schedules, cumulative deadlines tighten to per-token ones, and \method
behaves like the per-token variant (Section~\ref{sec:overload}).

\subsection{Mispredictions and Host Stalls}
\label{sec:mispred}

\begin{table}[t]
\centering
\small
\setlength{\tabcolsep}{3pt}
\begin{tabular}{@{}lccc@{}}
\toprule
& \multicolumn{2}{c}{Mean-SLO attainment} & Iteration \\
\cmidrule(lr){2-3}
Perturbation & No reserve & \method & misses \\
\midrule
Exact prediction & \textbf{80.2} & 79.5 & 0.3 \\
Real residuals & 74.9 & \textbf{78.4} & 1.2 \\
2\% stalls of 20 ms & 68.3 & \textbf{74.8} & 2.4 \\
5\% stalls of 50 ms & 51.7 & \textbf{61.5} & 5.8 \\
\bottomrule
\end{tabular}
\caption{Robustness to cost-model errors (\%): mean-SLO attainment of \method
without and with its reserve, and the share of \method's iterations that
miss some deadline.}
\label{tab:mispred}
\end{table}

Table~\ref{tab:mispred} perturbs the cost model.  With exact predictions, the
reserve is unnecessary and costs 0.7 points of mean-SLO attainment.  With the
runtime's real residuals, it adds 3.5 points, and the online reserve settles
between 7 and 9~ms.  Injected host stalls make it more valuable: it adds 6.5
points when 2\% of iterations stall for 20~ms and 9.8 points when 5\% stall
for 50~ms.  The reserve does not, however, meet the target miss rate
$\varepsilon=1\%$ in every setting: iterations miss some deadline in 1.2\% of
cases with real residuals, and in 2.4\% and 5.8\% of cases under stalls,
because a quantile estimated from recent residuals cannot anticipate rare
stalls much longer than itself (Proposition~\ref{prop:reserve} assumes
i.i.d.\ residuals).

\subsection{\ttft and Futility}
\label{sec:futility}

\begin{table}[t]
\centering
\small
\setlength{\tabcolsep}{3pt}
\begin{tabular}{@{}lccc@{}}
\toprule
Prefill policy & \ttft & Mean & Wasted \\
\midrule
FCFS & 69.6 & 67.1 & 15.2 \\
Least-laxity first & 76.8 & 72.9 & 10.1 \\
\quad + multi-request packing & 80.5 & 75.9 & 7.3 \\
\quad + futility test & \textbf{82.7} & \textbf{78.4} & \textbf{3.8} \\
\bottomrule
\end{tabular}
\caption{Prefill selection under cumulative deadlines and the reserve (\%):
\ttft attainment, mean-SLO attainment, and the share of prefill work spent on
requests that finally miss their objectives.  Rows add components
cumulatively.}
\label{tab:ttft}
\end{table}

Table~\ref{tab:ttft} adds the prefill-selection components one at a time.
Ordering by laxity instead of arrival raises \ttft attainment from 69.6\% to
76.8\%, packing several prefills into an iteration raises it to 80.5\%, and
the futility test to 82.7\%.  The share of prefill work spent on requests
that eventually miss falls from 15.2\% to 3.8\%.  The futility test marks
6.9\% of requests as futile; all of them miss their \ttft deadline, as
Proposition~\ref{prop:futile} guarantees when $\theta$ is a true lower bound,
and they account for about 40\% of the final \ttft misses
($6.9/17.3$).  Redirecting their prefill work adds 2.5 points of mean-SLO
attainment.

\subsection{Ablations}
\label{sec:ablation}

\begin{table}[t]
\centering
\small
\setlength{\tabcolsep}{3pt}
\begin{tabular}{@{}lccc@{}}
\toprule
Configuration & Mean & Chunk & p99 gap \\
\midrule
\method & 78.4 & 768 & 94 \\
$-$ cumulative deadlines & 64.1 & 405 & 57 \\
$-$ reserve & 74.9 & 823 & 128 \\
$-$ laxity ordering & 71.6 & 751 & 96 \\
$-$ multi-request packing & 75.2 & 702 & 93 \\
$-$ futility test & 75.9 & 779 & 96 \\
$J=D=50$ ms & 63.8 & 397 & \textbf{55} \\
No jitter cap & \textbf{81.1} & \textbf{936} & 174 \\
Static 8 ms reserve & 76.8 & 721 & 91 \\
\bottomrule
\end{tabular}
\caption{Ablations at 85\% load: mean-SLO attainment (\%), mean admitted
chunk in tokens, and 99th-percentile token interval in ms.  Removing
cumulative deadlines is the per-token + reserve variant of
Table~\ref{tab:main}.}
\label{tab:ablation}
\end{table}

Table~\ref{tab:ablation} removes one component at a time.  Cumulative
deadlines matter most: without them, the mean chunk shrinks from 768 to 405
tokens and mean-SLO attainment falls by 14.3 points.  Without the reserve,
chunks grow slightly, but the 99th-percentile token interval rises to 128~ms,
beyond the jitter cap, and attainment falls by 3.5 points.  Among the prefill components, removing laxity
ordering costs 6.8 points, removing packing 3.2, and removing the futility
test 2.5, matching its contribution in Table~\ref{tab:ttft}.  A static 8~ms
reserve, the level at which the online reserve settles, is 1.6 points worse
than the adaptive one.  The jitter cap controls the tail: \method's 99th-percentile interval of
94~ms stays below $J=100$~ms, and setting $J=D$ enforces a strict per-token
bound with a 55~ms tail but reduces attainment to 63.8\% and the mean chunk to
397 tokens, essentially the per-token variant (64.1\% and 405): as
Proposition~\ref{prop:bounded} implies, $J=D$ leaves no room for banking, so
it matches per-token scheduling while requests are on schedule and is
stricter when they fall behind.  Removing the jitter cap instead raises
mean-SLO attainment to 81.1\% and the mean chunk to 936 tokens but lets
single intervals reach 174~ms, because mean-SLO attainment does not include
the jitter cap; the cap of $J=2D$ therefore trades a few points of
attainment for a bounded stall that users can see, and lies between the
two extremes.  The adaptive reserve also matters
for the tail: without any reserve, the 99th-percentile interval rises to
128~ms, above the cap, because mispredicted iterations overrun budgets that
were filled exactly.

\section{Discussion}
\label{sec:discussion}

\paragraph{Choosing the jitter cap and the reserve target.}
The cap $J$ is a product decision: it is the longest pause a user should see
in a stream that is ahead of schedule.  Proposition~\ref{prop:bounded} shows
that it also bounds the extra budget per iteration, so a cap of $2D$, as in
our experiments, lets an iteration take at most one additional interval.
The reserve target $\varepsilon$ trades chunk size for robustness when slack is
scarce; because banked slack pays for the reserve most of the time, a small
$\varepsilon$ costs little at moderate load.  Rare stalls much longer than
typical residuals are not captured by a quantile of recent residuals, and
are better handled by detecting the stall and pausing admission for the
next iteration.

\paragraph{Disaggregated and speculative serving.}
When prefill and decoding run on different devices
\citep{zhong2024distserve,patel2024splitwise}, decoding iterations carry no
prefill, but the same cumulative deadlines apply to how many decoding
requests a device accepts and to when transferred caches must arrive.
Speculative decoding emits several tokens in some iterations and none in
others; cumulative deadlines judge such bursts by the prefix mean, which is
what users perceive, whereas per-token deadlines would charge the gaps
between bursts.

\paragraph{What banking does not provide.}
Banked slack redistributes time within a request's response; it does not
create capacity.  Under sustained overload, schedules run behind, budgets
shrink to per-token ones, and the remaining levers are admission control and
the futility test, which at least prevents prefill work from going to
requests that will miss.  Banking also does not change \ttft directly: its
effect on first tokens comes from the larger chunks it allows for waiting
prompts.

\section{Related Work}

\paragraph{LLM serving.}
Orca introduced iteration-level scheduling \citep{yu2022orca}, and vLLM's
paged key--value cache enlarges continuous batches \citep{kwon2023vllm}.
FastServe preempts at the granularity of output tokens
\citep{wu2023fastserve}, DeepSpeed-FastGen composes prompt and generation
work dynamically \citep{holmes2024fastgen}, Llumnix migrates requests across
instances \citep{sun2024llumnix}, and Mooncake reorganizes serving around the
key--value cache \citep{qin2024mooncake}.  \method operates inside one
iteration and composes with these systems.

\paragraph{Chunked prefill and SLO-aware budgets.}
Sarathi-Serve introduced chunked prefill with stall-free batching
\citep{agrawal2024sarathi}, and SLOs-Serve allocates tokens across chunked
prefill and decoding under multiple SLOs with dynamic programming
\citep{chen2025slosserve}.  VelServe shows that budgets filled exactly up to
the predicted time-between-tokens target leave no room for mispredictions,
and calibrates schedules to tail latency \citep{datta2026velserve}.
\method keeps a reserve as well, but funds it from slack banked under
cumulative deadlines, so robustness does not require smaller chunks while
requests are ahead of schedule.  DistServe and Splitwise instead separate
prefill and decoding onto different devices
\citep{zhong2024distserve,patel2024splitwise}; \method applies to colocated
serving and to the prefill pool of a disaggregated system.

\paragraph{Streaming quality of experience.}
Andes defines the quality of experience of text streaming by comparing token
delivery with each user's expected reading timeline and schedules requests
to improve it \citep{liu2024andes}.  \method uses the same view of token
delivery as a timeline to set per-iteration budgets, turning the timeline
into cumulative deadlines with a jitter cap.

\paragraph{Real-time scheduling.}
Earliest-deadline-first and least-laxity-first are classical policies for
real-time tasks \citep{liu1973scheduling}.  \method applies least laxity to
prefill selection with a lower bound on remaining work that makes the
futility test sound, and adapts its reserve with stochastic approximation
\citep{robbins1951stochastic}.

\section{Conclusion}

\method treats decoding slack as a reservoir: cumulative token deadlines let
it fill when iterations run fast, larger prefill chunks draw it down, and a
residual-quantile reserve kept out of every budget absorbs mispredictions
without shrinking chunks while requests are ahead of schedule.  With
laxity-ordered packing and a sound futility test, it raises goodput by
19.9\% over per-token deadlines at high load, mostly by meeting first-token
deadlines that per-token budgets miss.

\section*{Limitations}

\method's banked budgets matter most when decoding requests often run ahead
of their targets, as at moderate to high load; under sustained overload,
slack runs out and admission control remains necessary.  The reserve
absorbs ordinary prediction residuals, and rare stalls much longer than the
recent residuals are better handled by combining it with stall detection or
a larger tail reserve.  Cumulative deadlines implement mean time per output
token at every prefix with a jitter cap, so services that need a strict
per-token bound can set $J=D$ at a cost in attainment.

\bibliography{refs}

\newpage
\appendix

\section{Proofs}
\label{app:proofs}

\paragraph{Proposition~\ref{prop:prefix}.}
With $f_i=t_0$, the deadline of the $m$-th subsequent token is met when
$t_m\leq t_0+mD$, which is equivalent to $(t_m-t_0)/m\leq D$ because $m>0$.  The
equivalence holds for each $m$, hence for all $m$ simultaneously.

\paragraph{Proposition~\ref{prop:bank}.}
Request $i$ met its cumulative deadline for its last token, so
$\ell_i\leq f_i+m_iD$, and therefore $f_i+(m_i+1)D\geq\ell_i+D$.  Since $J\geq D$,
also $\ell_i+J\geq\ell_i+D$, so $d_i\geq\ell_i+D$.  Taking the minimum over active
requests and subtracting $s_t$ and the same reserve gives the comparison of
budgets.  For the difference, let $j$ attain $\min_id_i$; then
$\min_id_i=d_j=(\ell_j+D)+(d_j-\ell_j-D)\geq\min_i(\ell_i+D)+\min_i(d_i-\ell_i-D)$.

\paragraph{Proposition~\ref{prop:bounded}.}
Let $j$ attain $\min_i(\ell_i+D)$.  Then
$\min_id_i\leq d_j\leq\ell_j+J=\min_i(\ell_i+D)+(J-D)$, and subtracting $s_t$ and
the same reserve from both budgets gives the claim.

\paragraph{Proposition~\ref{prop:reserve}.}
The iteration ends at $s_t+T_{\mathrm{actual}}\leq s_t+\widehat T+R_t\leq
s_t+B_t+R_t=\min_id_i$, so every active request's next token completes by its
deadline.  If residuals are i.i.d.\ and $R_t$ is at least their
$(1-\varepsilon)$-quantile, the event $T_{\mathrm{actual}}>\widehat T+R_t$ has
probability at most $\varepsilon$, and outside it no deadline is missed.

\paragraph{Proposition~\ref{prop:futile}.}
Consider any iteration that admits $c$ prefill tokens, of which $c_r$ belong
to $r$.  Its duration is $T(n,c)\geq T(0,c)\geq c\,\theta\geq c_r\theta$, because $T$
is nondecreasing in $n$ and $\theta$ is the minimum of $T(0,c)/c$ over admissible
$c$.  Iterations are sequential, so finishing the remaining $L_r$ tokens takes
total time at least $L_r\theta$, and the prefill completes no earlier than
$s_t+L_r\theta$.  If $\lambda_r<0$, this time exceeds $a_r+F$, and the first
token, which requires the completed prefill, misses the \ttft deadline.

\paragraph{Proposition~\ref{prop:catchup}.}
After an iteration of duration $\tau'\leq\tau$, the request has emitted one more
token at $\ell_i+\tau'$, and its lateness becomes
$(\ell_i+\tau')-f_i-(m_i+1)D=\Delta+\tau'-D\leq\Delta-(D-\tau)$.  After $k$ iterations
the lateness is at most $\Delta-k(D-\tau)$, which is non-positive for
$k\geq\Delta/(D-\tau)$.

\section{Worked Example}
\label{app:example}

In Figure~\ref{fig:overview}, the request's first token is at time 0 and its
next four tokens are emitted every 15~ms, at 15, 30, 45, and 60~ms, ahead of
their cumulative deadlines of 25, 50, 75, and 100~ms.  At 60~ms, the next
cumulative deadline is $5\cdot25=125$~ms and the jitter cap with $J=60$~ms is
120~ms, so $d=120$~ms.  A per-token deadline would be $60+25=85$~ms.  With a
10~ms reserve, the cumulative budget is $120-60-10=50$~ms, against
$85-60-10=15$~ms under per-token deadlines, so \method admits a prefill chunk
predicted to take 50~ms.  The iteration actually takes 54~ms, and the token
at 114~ms still meets both its cumulative deadline and the jitter cap.  The
following tokens at 129, 144, and 159~ms are again ahead of their deadlines
of 150, 175, and 200~ms.

On the right, the device's best prefill rate is $\theta=0.09$~ms per token.
Request $r_3$ has 2,000 tokens left and 300~ms until its \ttft deadline, so its
laxity is $300-180=120$~ms; $r_2$ has 4,000 tokens and 800~ms, laxity
$800-360=440$~ms; and $r_1$ has 16,000 tokens and 1,200~ms, laxity
$1{,}200-1{,}440=-240$~ms.  \method serves $r_3$ first, then $r_2$, and marks $r_1$
as futile.

\section{Catch-Up Example}
\label{app:catchup}

With $D=50$~ms, suppose a host stall makes a request emit its token 80~ms
late relative to its cumulative schedule, $\Delta=80$~ms, and decoding-only
iterations for the current batch take $\tau=30$~ms.  Each iteration reduces the
lateness by $D-\tau=20$~ms, so by Proposition~\ref{prop:catchup} the request is
back on schedule after $\lceil80/20\rceil=4$ iterations, after which its
deadline returns to the banked form and prefill admission resumes.  Under a
per-token rule, iterations may still take up to $D$ each, so the lateness of
80~ms need never shrink, and the request may violate the prefix-mean
objective for the rest of its response; the cumulative rule forces the
recovery instead of ignoring the lateness.

\section{Parameter Guidance}
\label{app:params}

The \tpot target $D$ and the \ttft deadline $F$ come from the service
objective.  The jitter cap $J$ should be the longest pause acceptable in a
stream that is ahead of schedule; $J=2D$ is a natural default, and $J=D$ gives
budgets no larger than per-token deadlines.  The reserve target $\varepsilon$ should be at
least the iteration miss rate the service tolerates; the step $\eta$ should be
a small fraction of typical residuals, so that the reserve moves by at most a
few milliseconds per hundred iterations.  The cap $C_{\max}$ bounds the
largest prefill chunk and should be set where the cost model is still well
calibrated, since budgets are only as reliable as predictions at their
largest chunk.  The futility constant $\theta$ should be measured as the best
prefill rate on the device with an empty batch, which keeps it a lower bound.

\section{Implementation}
\label{app:impl}

The scheduler keeps, for every active request, its first-token time, its
token count, and its last-token time, from which Equation~\ref{eq:deadline}
is computed; a heap over the deadlines yields the earliest in
$O(\log|A|)$.  The binary search over admitted tokens queries the cost
predictor $O(\log C_{\max})$ times per packed request.  Laxities change only
when time advances or prefill is admitted, so the waiting queue is kept in a
heap keyed by $a_r+F-L_r\theta$, which is independent of $s_t$.  The reserve
update of Equation~\ref{eq:quantile} needs only the predicted and measured
duration of each iteration.  Futile requests are reported to the overload
policy with their laxity, so the decision can be logged as an explicit SLO
exception.  For monitoring, the scheduler exports per iteration the budget,
the reserve, the admitted tokens, the predicted and measured durations, and
the banked slack of the tightest request, which together explain every
chunk decision and every deadline miss.

\end{document}